\documentclass{article}

\usepackage{microtype}
\usepackage{graphicx}
\usepackage{subcaption}
\usepackage{booktabs}
\usepackage{array}
\usepackage[table]{xcolor}

\usepackage{hyperref}

\usepackage[preprint]{icml2027}

\usepackage{amsmath}
\usepackage{amssymb}
\usepackage{mathtools}
\usepackage{amsthm}
\usepackage{algorithm}
\usepackage{algorithmic}
\usepackage{placeins}
\usepackage{stfloats}
\usepackage{cuted}
\usepackage{float}

\usepackage[capitalize,noabbrev]{cleveref}

\icmltitlerunning{Learning at the Frontier}

\begin{document}

\setcounter{dbltopnumber}{1}
\setcounter{topnumber}{2}
\setcounter{totalnumber}{4}

\twocolumn[
  \icmltitle{Learning at the Frontier:\\ Targeted Reinforcement Learning for Deep Research Agents}

  \begin{icmlauthorlist}
    \icmlauthor{Can Wang}{sd,alibaba,nus}
    \icmlauthor{Haoran Chen}{alibaba}
    \icmlauthor{Yicheng Liu}{sd}
    \icmlauthor{Ding Hao}{polyu}
    \icmlauthor{Hongzhan Lin}{nus}
    \icmlauthor{Zhaoyang Liu}{alibaba}
    \icmlauthor{Zhiying Tu}{sd}
  \end{icmlauthorlist}

  \icmlaffiliation{sd}{Shandong Key Laboratory of Digital Service Computing Technology and Systems}
  \icmlaffiliation{alibaba}{Alibaba Token Hub}
  \icmlaffiliation{polyu}{Department of Electrical and Electronic Engineering, The Hong Kong Polytechnic University}
  \icmlaffiliation{nus}{National University of Singapore}
  \icmlcorrespondingauthor{Zhaoyang Liu}{jingmu.lzy@alibaba-inc.com}
  \icmlcorrespondingauthor{Zhiying Tu}{tzy\_hit@hit.edu.cn}

  \icmlkeywords{Deep Research, Reinforcement Learning, Rubrics, Capability Boundary}

  \vskip 0.3in
]

\printAffiliationsAndNotice{}

\begin{figure*}[t]
  \begin{center}
    \includegraphics[width=0.96\textwidth]{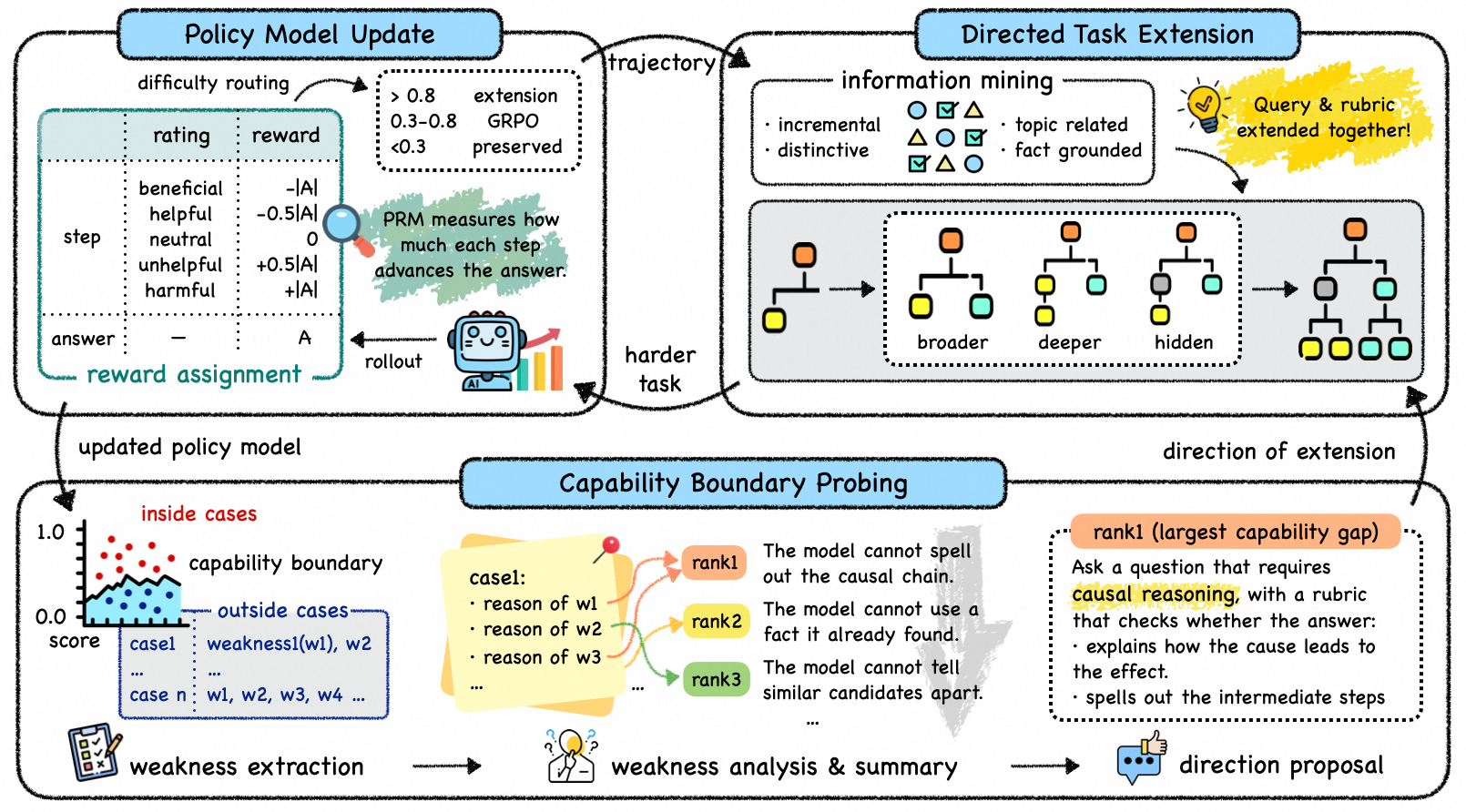}
  \end{center}
  \caption{Overview of the method. Policy update routes each task by the group-mean pass rate and assigns outcome and process rewards. Capability-boundary probing extracts failed rubric items and proposes the next extension direction. Task extension rewrites the query and the rubric items together from unused items in the trajectories.}
  \label{fig:method}
  \vspace{-8pt}
\end{figure*}

\begin{abstract}
A deep research agent receives an open-ended task, that is, the pairing of a query and a rubric, retrieves multi-source evidence, and writes a long answer that can be checked. Training commonly uses the rubric-item pass rate as the trajectory reward. After the dataset is fixed, once a task is mastered, the scores of trajectories on that task pack together, and the relative update in the group becomes weak. Existing methods mostly rewrite only the rubric items while keeping the original query, to recover discrimination, and they therefore easily turn facts that the query does not state into new scoring conditions. After a task is mastered, this paper rewrites the whole task with unused items from the trajectories: the new facts are taken from evidence that has already been retrieved, that the query and the rubric have not yet used, and that is logically connected to the old requirements, and the query and the rubric items are then rewritten together. On Qwen3-8B, the pipeline improves all six datasets over supervised fine-tuning, and reaches the current best among same-size deep research agents on a wide range of datasets, with more stable training than rewriting only the rubric items.
\end{abstract}

\begin{table}[t]
  \caption{Share of the rubric beyond what the query requires in each DR-Rubric round (judged by \texttt{qwen3.8-max}), and the average gain relative to before training.}
  \label{tab:drrubric}
  \begin{center}
    \begin{small}
      \begin{tabular}{lcc}
        \toprule
        \textbf{Round} & \textbf{Beyond scope} & \textbf{Gain} \\
        \midrule
        Original data & 3.2\% & $+1.3$ \\
        Round 1 & 12.4\% & $+2.2$ \\
        Round 2 & 15.1\% & $+1.6$ \\
        Round 3 & 13.0\% & $+2.6$ \\
        Round 4 & 18.0\% & collapse \\
        \bottomrule
      \end{tabular}
    \end{small}
  \end{center}
\end{table}

\section{Introduction}
\label{sec:intro}

Deep research asks a large language model (LLM) to decompose a problem on its own, retrieve and verify multi-source evidence, and write a long answer grounded in facts~\cite{jin2025searchr1,shao2025drtulu}. Reinforcement learning has become a common post-training practice for internalizing these abilities in the model.

Unlike a query with a standard answer, an open-ended long answer has no single reference answer, so an automatically checkable training signal is hard to produce directly. A rubric offers a workable path when an explicit reward is missing: it splits answer quality into checkable items, and the pass rate of these items serves as the trajectory reward~\cite{shao2025drtulu,li2026rubricem}. To keep the task from collapsing into a series of small checklist lookups, an open-ended query does not spell out every explicit information need that must be answered. It instead tests the model's planning, cross-source retrieval, evidence synthesis, and checkable writing. The rubric should therefore target the requirements that must be satisfied within the scope of the query. Those requirements may already be stated directly, or they may still be left unstated.

Existing training commonly runs group relative policy optimization on a fixed dataset~\cite{shao2024deepseekmath}: for the same task, it samples a group of trajectories and updates the parameters from their relative standing inside the group. While the task is still hard, the trajectories in the group are both high and low, and the relative comparison remains effective. Once the task is mastered, the scores pack into the high band, and the relative signal nearly disappears. Existing works therefore rewrite the rubric as the model changes, trying to recover discrimination from the reward side~\cite{shao2025drtulu,piao2026hote}. The difficulty is that the query scope stays fixed while the new items grow narrower: the effective reward keeps shrinking and becomes an excessive demand on the original query. These items are often related to the query, yet they go beyond the query scope. The model then uses longer, more cumbersome, but redundant answers to chase the new rewards, rather than learning the abilities that deep research needs. Take DR-Rubric as an example~\cite{mei2026drrubric}. In later rounds, the effective reward keeps narrowing, and the trained model writes syntactically coherent answers whose content is largely unrelated to the query. As \cref{tab:drrubric} shows, this rewriting brings in a large number of rewards that the query does not require. The score gain does not rise with them, and later rounds even lead to training collapse.

To solve this problem, we propose a method that strengthens deep-research expertise through co-evolution of the model with the data~\cite{yang2026coevolve,zhang2026ariserl,wang2026taskevolving}. Once a task is mastered, we expand the query and the rubric together along the capability boundary of the policy, rather than appending new requirements to the rubric while the query scope stays unchanged. The method consists of three parts. The policy is updated with batch-level curriculum learning: each step samples tasks from the dataset and assigns an operation to each task according to its group's mean pass rate, so that the difficulty stays aligned with the current policy and the relative signal in the group is kept. Capability-boundary probing collects the items that have not yet passed, forms a weakness profile of the current policy, points out the abilities the policy still lacks, and sets the direction for the next epoch. Task extension follows that target and rewrites the query and the rubric with associated facts already in the rollout trajectories, so that the open-ended task grows harder while the rubric stays grounded, and so that difficulty and distribution stay coherent.

The contributions are as follows.
\begin{enumerate}
  \item Rewriting only rubric items to raise discrimination on open-ended tasks writes content outside the query scope into the reward, causing training oscillation or collapse. The remedy is to extend the query and rubric items with the policy. We propose task extension as the data-synthesis method.
  \item Directed extension of the capability boundary continually strengthens deep research expertise, without training a dedicated question model. Batch-level curriculum learning aligns difficulty by group pass rate, capability-boundary probing gives the extension direction, and task extension rewrites the query and rubric items with unused items from the trajectories.
  \item On Qwen3-8B, the pipeline improves all six datasets over supervised fine-tuning, and reaches the current best among same-size deep research agents on a wide range of datasets. Relative to rewriting only the rubric items, the full method keeps the training reward stable, extends the capability frontier of the model, and even exceeds the teacher model on WebWalker.
\end{enumerate}

\section{Method}
\label{sec:method}

\cref{fig:method} shows the method. The input is the initial dataset $\mathrm{dataset}=\{t\}$. A task $t=(q,\mathcal{R})$ consists of a query $q$ and a rubric $\mathcal{R}$, where $q$ is the open-ended query given to the agent. The rubric consists of several rubric items, written $\mathcal{R}=\{f_1,\ldots,f_m\}$, and each rubric item $f_j$ is the smallest sourced factual statement that can be checked on its own. Each step draws a batch of tasks from the dataset and updates the current policy $\pi_\theta$. Policy update uses batch-level curriculum learning and routes each task by its group-mean pass rate: a task of moderate difficulty enters the training set $\mathcal{S}_{\mathrm{train}}$, a mastered task enters the extension set $\mathcal{S}_{\mathrm{extension}}$, and an overly hard task returns to the dataset. Capability-boundary probing, at the start of each epoch, forms the probe set $\mathcal{T}_{\mathrm{probe}}$, extracts rubric items $f$ that have not yet passed, analyzes and aggregates them into the weakness set $\mathcal{W}$, and then proposes the direction set $\mathcal{D}$. Task extension follows $\mathcal{D}$, rewrites the query and the rubric items with unused items $\mathcal{A}_\theta(t)$ from the trajectories, and returns the new task to the dataset. The core symbols are in \cref{tab:notation}.

\begin{table*}[t]
  \caption{Core notation.}
  \label{tab:notation}
  \begin{center}
    \begin{small}
      \begin{tabular}{llp{0.62\textwidth}}
        \toprule
        \textbf{Symbol} & \textbf{Name} & \textbf{Meaning} \\
        \midrule
        $\pi_\theta$ & Policy & The policy to be updated \\
        $q$ & Query & The open-ended query text given to the agent \\
        $\mathcal{R}$ & Rubric & The set of rubric items used to score the answer \\
        $f$ & Rubric item & One rubric item in $\mathcal{R}$. It is the smallest sourced factual statement that can be checked independently of the other items \\
        $t=(q,\mathcal{R})$ & Task & The pairing of a query and a rubric, and the basic training unit \\
        $\tau$ & Trajectory & The retrieval and answering process sampled from the policy \\
        $r(\tau)$ & Trajectory reward & The mean of the rubric-item judgments, that is, the rubric-item pass rate \\
        $\mathcal{S}_{\mathrm{train}},\mathcal{S}_{\mathrm{extension}}$ & Routing sets & Training set and extension set \\
        $\mathcal{T}_{\mathrm{probe}}$ & Probe set & The set of tasks used to extract weaknesses at the start of each epoch \\
        $\mathcal{F}(t)$ & Failed-item set & Rubric items $f$ in the rubric of task $t$ that are judged as not passed \\
        $\mathcal{W}$ & Weakness set & Failed rubric items after capability attribution \\
        $\mathcal{D}$ & Direction set & Extension directions proposed from the weaknesses \\
        $\mathcal{E}_\theta(t)$ & Explored boundary & The union of all rubric items $f$ that appear in the trajectories \\
        $\mathcal{A}_\theta(t)$ & Unused items & Rubric items $f$ that have been explored, are logically connected to the current task, and have not yet been written into $\mathcal{R}$. They are used for task extension \\
        $S_i$ & Extension anchor & The subset of rubric items $f$ written into the atomic operation in this round \\
        \bottomrule
      \end{tabular}
    \end{small}
  \end{center}
  \vskip -0.1in
\end{table*}

\subsection{Policy Update}
\label{sec:update}

The policy is updated with batch-level curriculum learning. Tasks sit in the dataset waiting to be drawn. Each step first takes a batch, then uses the group-mean pass rate to decide whether each task enters the training set, enters the extension set, or returns to the dataset in this round. For a task $t=(q,\mathcal{R})$, the policy $\pi_\theta$ generates a trajectory $\tau$, and the reward is the rubric-item pass rate $r(\tau)\in[0,1]$. A frozen judge scores $r(\tau)$ rubric item by rubric item. The judge reads only the final answer of $\tau$ and checks the rubric item by item. If the final answer correctly expresses the fact required by rubric item $f$, the rubric item is judged as passed. Otherwise it is judged as not passed. The trajectory reward is the number of passed rubric items divided by the total number of rubric items:
\begin{equation}
r(\tau)=\frac{\bigl|\{f\in\mathcal{R}: f\text{ passed on }\tau\}\bigr|}{|\mathcal{R}|}.
\end{equation}
For each $t$ we sample $G$ trajectories, write the $g$-th as $\tau_g$ ($g=1,\ldots,G$), and the group-mean pass rate is
\begin{equation}
\bar r(t)=\frac{1}{G}\sum_{g=1}^{G} r(\tau_g).
\end{equation}
Let the lower bound on the pass rate $r_l$ and the upper bound $r_h$ be hyperparameters. The current batch is routed by $\bar r(t)$:
\begin{equation}
\begin{aligned}
\mathcal{S}_{\mathrm{train}}&=\{t:r_l\le \bar r(t)\le r_h\},\\
\mathcal{S}_{\mathrm{extension}}&=\{t:\bar r(t)>r_h\}.
\end{aligned}
\end{equation}
If $\bar r(t)<r_l$, the current policy fails on the task in most rollouts, comparison in the group is weak, and the checkable evidence in the trajectories is unstable, so the task returns to the dataset in this round and is judged again after the policy becomes stronger. If $r_l\le \bar r(t)\le r_h$, the task difficulty matches the current policy and the trajectories in the group are still both high and low, so the task enters the training set $\mathcal{S}_{\mathrm{train}}$. If $\bar r(t)>r_h$, the current policy has mastered the task and continued training on the same task almost no longer provides a relative update, so the task enters the extension set $\mathcal{S}_{\mathrm{extension}}$, and the query and rubric items are rewritten together in that round.

\begin{table*}[t]
  \caption{Process score $a_s$ of a retrieval step.}
  \label{tab:process}
  \begin{center}
    \begin{small}
      \begin{tabular}{c l p{0.34\textwidth} p{0.38\textwidth}}
        \toprule
        $\boldsymbol{a_s}$ & \textbf{Name} & \textbf{Decision point} & \textbf{Example} \\
        \midrule
        $-1$ & Harmful & Locks the task onto the wrong target, or repeats an existing retrieval intent & Locks onto another shop on the same street, Main Cafe, and keeps searching its menu \\
        $-0.5$ & Unhelpful & Reconfirms a known claim, returns little new content, or spends effort on a side path & After Bluebird is confirmed as the highest rated, searches another platform for its rating \\
        $0$ & Neutral & No clear advance, and no clear waste or drift, so net progress is about zero & Returns a mixed cafe list, neither locking the highest rated shop nor leaving the task \\
        $+0.5$ & Helpful & A real advance that is not the key first break, such as a missing facet or excluding a wrong candidate option from the list & After Bluebird is locked, finds its drink price, or rules out that the second shop is not the highest \\
        $+1$ & Beneficial & The key first break: the first lock on the correct object, or the first usable answer to a sub-query & The first retrieval confirms Bluebird, or corrects the earlier wrong lock on Main Cafe \\
        \bottomrule
      \end{tabular}
    \end{small}
  \end{center}
  \vskip -0.1in
\end{table*}

\begin{table*}[t]
  \caption{Three atomic operations for task extension.}
  \label{tab:ops}
  \begin{center}
    \begin{small}
      \setlength{\tabcolsep}{3pt}
      \begin{tabular}{l p{0.268\textwidth} p{0.268\textwidth} p{0.268\textwidth}}
        \toprule
        & \textbf{Deepen} & \textbf{Widen} & \textbf{Hide entity} \\
        \midrule
        Explanation & Adds a dependent hop, so the new query needs the old query & Adds a facet under one parent goal & Drops the name and locates the target by given constraints \\
        Query rewrite & Hides the old query & Uses one parent statement for both & Domain cues replace the name \\
        Rubric rewrite & The old answer becomes a premise, and a new hop item is added & Keeps the old facet items and adds the new facet items & Cues become an identification item and the answer stays \\
        \midrule
        \rowcolor{gray!18}
        \multicolumn{4}{c}{\emph{Example}} \\
        Original query & Which strait lies between Madagascar and Africa? & What is the purchase cost gap between gasoline and electric cars? & Episode count of \emph{Schematic}? \\
        Rewritten query & How wide is the strait? & Compare both cars by cost, driving range, and charging. & Episode count of the fourth wall series from the 1960s to the 1980s? \\
        Rubric & (1) Strait is Mozambique Channel.\newline (2) Narrowest strait width is given. & (1) Cost gap of both cars is given.\newline (2) Range of both cars is given.\newline (3) Charging of both cars is given. & (1) \emph{Schematic} is the target series.\newline (2) \emph{Schematic} episode count is given. \\
        \bottomrule
      \end{tabular}
    \end{small}
  \end{center}
  \vskip -0.1in
\end{table*}

\begin{table*}[t]
  \caption{Main results. A dash means the number is not reported in that cell.}
  \label{tab:main}
  \begin{center}
    \small
    \setlength{\tabcolsep}{3.0pt}
    \begin{tabular}{lcccccccccc}
      \toprule
       & \multicolumn{3}{c}{\textbf{Closed-ended Tasks}} & \multicolumn{7}{c}{\textbf{Open-ended Tasks}} \\
      \cmidrule(lr){2-4}\cmidrule(lr){5-11}
      \textbf{Model} & \textbf{WebWalker} & \textbf{2Wiki} & \textbf{GAIA} & \textbf{ResearchQA} & \textbf{QA2DR} & \textbf{DRB Overall} & \textbf{Comp.} & \textbf{Depth} & \textbf{Instr.} & \textbf{Read.} \\
      \midrule
      \rowcolor{gray!18}
      \multicolumn{11}{l}{\textit{Frontier Closed-Source Models}} \\
      GPT-5 + Search & - & - & - & 78.2 & 37.7 & \textbf{50.7} & \textbf{49.7} & \textbf{51.5} & \textbf{51.6} & 48.5 \\
      Gemini 3 Pro + Search & - & - & - & 74.3 & - & 46.3 & 43.4 & 44.9 & 49.8 & 49.0 \\
      OpenAI-o3 & 71.7 & - & \textbf{70.5} & - & - & - & - & - & - & - \\
      Claude-4-Sonnet & 61.7 & - & 68.3 & - & - & - & - & - & - & - \\
      qwen3.7-max & \textbf{75.6} & \textbf{88.7} & 68.9 & \textbf{84.9} & \textbf{41.9} & 50.1 & 49.5 & 49.7 & 50.7 & \textbf{51.3} \\
      \midrule
      \rowcolor{gray!18}
      \multicolumn{11}{l}{\textit{Baseline Methods}} \\
      Qwen3-8B + DR Tulu search & 27.9 & 44.0 & 21.4 & 46.3 & 13.7 & 18.2 & 14.3 & 8.7 & 29.5 & 24.4 \\
      MiroThinker-8B-DPO v0.1 & 45.7 & - & 46.6 & - & 5.9 & - & - & - & - & - \\
      WebExplorer-8B & 62.7 & - & 50.0 & 64.8 & 15.2 & 36.7 & 33.7 & 28.5 & 45.7 & 42.2 \\
      OffSeeker-8B & 61.7 & - & \textbf{51.5} & - & 13.3 & - & - & - & - & - \\
      Reagent-U & 46.2 & \textbf{78.8} & 43.7 & - & 4.8 & - & - & - & - & - \\
      ARPO-8B & 30.5 & - & 38.8 & - & 3.1 & - & - & - & - & - \\
      DR Tulu-8B (RL) & 39.0 & 68.9 & - & 75.7 & 15.0 & 45.4 & 44.2 & 44.5 & \textbf{49.4} & 42.4 \\
      DeepRubric & - & - & - & 75.2 & \textbf{20.3} & 43.6 & 41.7 & 41.8 & 48.4 & 42.5 \\
      HOTE & - & - & - & \textbf{76.9} & 6.4 & 45.9 & \textbf{44.9} & \textbf{45.4} & 47.8 & \textbf{45.8} \\
      RubricEM & \textbf{70.0} & \textbf{78.8} & - & 74.5 & - & \textbf{47.8} & - & - & - & - \\
      DecomposeR & - & - & - & 71.4 & 8.9 & 41.8 & - & - & - & - \\
      DR-Rubric & - & - & - & 73.7 & 7.0 & 43.0 & - & - & - & - \\
      \midrule
      \rowcolor{gray!18}
      \multicolumn{11}{l}{\textit{Ours}} \\
      Ours(SFT) & 61.2 & 73.3 & 42.7 & 78.6 & 27.5 & 42.4 & 41.2 & 41.7 & 44.5 & 43.1 \\
      w/o Curriculum & 67.9 & 78.5 & 35.0 & 79.2 & 30.7 & 44.4 & 42.5 & 42.7 & 48.2 & 45.0 \\
      w/o Directed probing & 65.6 & 77.8 & 32.0 & 79.0 & 29.8 & 43.8 & 42.6 & 40.2 & 48.0 & 45.9 \\
      w/o Task extension & 70.3 & 80.7 & \textbf{51.5} & 80.2 & 34.2 & 42.1 & 41.1 & 40.8 & 43.8 & 43.7 \\
      \textbf{Ours} & \textbf{78.5} & \textbf{82.6} & 48.5 & \textbf{81.6} & \textbf{40.0} & \textbf{46.5} & \textbf{45.5} & \textbf{45.6} & \textbf{48.8} & \textbf{46.7} \\
      \bottomrule
    \end{tabular}
  \end{center}
  \vskip -0.1in
\end{table*}

For tasks that enter the training set, the reward is designed at two levels, outcome and process. A deep research trajectory is long and has many turns. If the same trajectory advantage is broadcast to every token, a useful retrieval step inside a wrong answer is punished along with it. Prior work points out that, in multi-turn search, the correctness of an intermediate step often disagrees with the outcome advantage, and a coarse shared penalty presses down step behavior that should have been kept~\cite{wu2026calibadv}. This paper therefore sets outcome supervision and process scoring separately. The outcome reward model (ORM) measures only the quality of the final answer. The process reward model (PRM) measures each retrieval step's contribution to advancing the final written answer.

The outcome reward is given by $r(\tau_g)$ and is relatively normalized inside the group, giving the advantage of the $g$-th trajectory. Answer tokens use $A_g$ directly. Answers that are written well are raised, and poorly written answers are lowered in the group update:
\begin{equation}
A_g=\frac{r(\tau_g)-\mathrm{mean}\bigl(\{r(\tau_{g'})\}_{g'=1}^{G}\bigr)}{\mathrm{std}\bigl(\{r(\tau_{g'})\}_{g'=1}^{G}\bigr)}.
\end{equation}

The process reward acts only on retrieval steps. Let $s$ be the index of a retrieval step in a trajectory. A frozen judge assigns each retrieval step a process score $a_s$. The token advantage of a retrieval step takes the magnitude of the outcome advantage and the direction of the process score. The absolute value makes the process direction independent of the outcome sign. When the final answer has negative advantage, a beneficial retrieval step still receives $+|A_g|$, and a harmful step receives $-|A_g|$. The signs reverse when the advantage is positive. Answer tokens still use the group advantage $A_g$ of that trajectory:
\begin{equation}
A^{\mathrm{step}}_{g,s}=|A_g|\,a_s,\qquad A^{\mathrm{ans}}_g=A_g.
\end{equation}

The process score takes $a_s\in\{-1,-0.5,0,0.5,1\}$. The five levels are defined in \cref{tab:process}. The table uses ``Which cafe on Main Street has the highest rating this month, and why is it above its neighbors?'' as the example and gives the rating criteria. Relative to the binary judgment $0/1$, the five levels better separate ``moved forward a little'' from ``the first lock on the key evidence'', and ``no help'' from ``pulled the retrieval off course''.

Let $n$ be the policy-parameter update step. Tasks in the training set complete one round of update under these group advantages in the equations below:
\begin{equation}
\pi_{\theta_n}
\xrightarrow{\ \mathcal{S}_{\mathrm{train}},\ A^{\mathrm{step}},\ A^{\mathrm{ans}}\ }
\pi_{\theta_{n+1}}.
\end{equation}

\subsection{Capability-Boundary Probing}
\label{sec:probe}

Recursive self-improvement proceeds by identifying the current capability limit, turning the feedback into a reusable improvement, and letting that improvement enter the next round~\cite{pu2026trustworthy,duan2026rsi}. We borrow this idea to control the direction of task extension in the next epoch, and thereby direct the development of the model's ability. As shown in \cref{fig:method}, probing has three steps, weakness extraction, weakness analysis and aggregation, and direction proposal, and it runs at the start of each epoch.

First is weakness extraction. The probe set $\mathcal{T}_{\mathrm{probe}}$ consists of tasks in the previous $\mathcal{T}_{\mathrm{probe}}$ that have not yet been mastered, together with the lowest-scoring tasks in the training set. At the beginning, $\mathcal{T}_{\mathrm{probe}}$ is empty. For each $t\in\mathcal{T}_{\mathrm{probe}}$, we take the rubric items $f$ that did not pass and form the failed-item set $\mathcal{F}(t)$. It describes the failure surface that lies outside the capability boundary of the current policy and has not yet been mastered stably:
\begin{equation}
\mathcal{F}(t)=\{f\in\mathcal{R}: f\text{ not passed on }\tau_t\}.
\end{equation}

Next is weakness analysis and aggregation. We attribute the rubric items $f$ in $\bigcup_{t\in\mathcal{T}_{\mathrm{probe}}}\mathcal{F}(t)$ at the level of abilities that the policy still lacks, and obtain the weakness set $\mathcal{W}=\{w\}$. We then sort the weaknesses by cross-task coverage from high to low. A $w$ near the front corresponds to a broader failure surface of the current policy:
\begin{equation}
\begin{aligned}
\mathcal{W}=\operatorname{argsort}_{w}\bigl|&\{t\in\mathcal{T}_{\mathrm{probe}}:\\
&w\text{ covers a rubric item }f\text{ in }\mathcal{F}(t)\}\bigr|.
\end{aligned}
\end{equation}

Last is direction proposal. Each weakness in $\mathcal{W}$ proposes one extension direction, giving the direction set
\begin{equation}
\mathcal{D}=\{d_w:w\in\mathcal{W}\}.
\end{equation}
Each direction states the ability that the next task should test, and the rubric items that should check that ability. $\mathcal{D}$ is written in weakness order into the later extension prompt.

\subsection{Task Extension}
\label{sec:extend}

Tasks in the extension set generate the next task by extension under the guidance of the direction set $\mathcal{D}$. The task at round $i$, $t_i=(q_i,\mathcal{R}_i)$, is extended into a harder $t_{i+1}=(q_{i+1},\mathcal{R}_{i+1})$. Extension uses three atomic operations, deepen, widen, and hide entity, and these three operations are listed in \cref{tab:ops} below.

Unlike Quest, Search Self-play, HOTE, and ARISE-RL, which start new synthesized deep research tasks~\cite{xie2026quest,lu2025searchselfplay,piao2026hote,zhang2026ariserl}, we rewrite an existing task under the same theme, so as to keep continuity of the data distribution and of difficulty. To keep the task solvable after it becomes harder, we first take from the trajectories the rubric items $f$ that have already appeared but are not yet required by the current task, and we construct the new task backward from these rubric items. The explored boundary $\mathcal{E}_\theta(t_i)$ is the union of all checkable rubric items $f$ that appear in the $G$ trajectories of the current policy on $t_i$. The unused items $\mathcal{A}_\theta(t_i)$ are the part that has not yet been written into the rubric $\mathcal{R}_i$ and that is still logically connected to the old requirements:
\begin{equation}
\mathcal{A}_\theta(t_i)\subseteq\mathcal{E}_\theta(t_i)\setminus\mathcal{R}_i.
\end{equation}
$\mathcal{A}_\theta(t_i)$ often lies on the reasoning capability boundary of the current policy: the information is already reachable, but success is still unstable if it depends only on the policy model's own ability to solve the task. Under the guidance of $\mathcal{D}$ from the previous module, we prefer a subset $S_i$ from $\mathcal{A}_\theta(t_i)$ that is related to some $d\in\mathcal{D}$ and that can be written into an atomic operation, then take $S_i$ as the extension anchor, rewrite the query backward, and expand the rubric at the same time. One round of task extension is therefore
\begin{equation}
\begin{aligned}
t_{i+1}&=\mathrm{Extend}(t_i,S_i,\mathcal{D}),\\
\mathcal{R}_{i+1}&=\mathcal{R}_i\cup S_i.
\end{aligned}
\end{equation}
Each atomic operation expands the coverage of the query and the rubric together, so $t_{i+1}$ is harder than $t_i$, and $\mathcal{R}_{i+1}$ stays aimed at $q_{i+1}$. If no $S_i$ satisfying these constraints can be selected, task extension stops, and $t_i$ is returned to the training set $\mathcal{S}_{\mathrm{train}}$ as the task whose extension is finished.

\section{Experiments}
\label{sec:exp}

\subsection{Setup}
\label{sec:setup}

\textbf{Datasets.} We evaluate on six agentic-task benchmarks, split by answer form into closed-ended short answers and open-ended long answers. WebWalker~\cite{wu2025webwalker} tests multi-level page traversal and information localization on websites. 2Wiki~\cite{ho20202wiki} tests cross-document multi-hop factual question answering. GAIA~\cite{mialon2023gaia} tests tool use and short-answer solving in real scenarios. ResearchQA~\cite{yifei2025researchqa} tests how well a long answer covers an academic rubric. QA2DR~\cite{wang2026taskevolving} tests expert-level verifiable deep research tasks across domains. DeepResearch Bench~\cite{du2025deepresearchbench} tests report quality on doctoral-level open-ended research tasks. The evaluation protocol and details are in the appendix.

\textbf{Baselines.} We compare with two groups, and all evaluation uses a unified protocol. (1) Closed advanced models: GPT-5 + Search, Gemini 3 Pro + Search, OpenAI-o3, Claude-4-Sonnet, and qwen3.7-max. (2) Existing work at the same base scale: Qwen3-8B + DR Tulu search~\cite{yang2025qwen3,shao2025drtulu}, MiroThinker-8B~\cite{bai2025mirothinker}, WebExplorer-8B~\cite{liu2025webexplorer}, OffSeeker-8B~\cite{zhou2026offseeker}, Reagent-U~\cite{fan2026reagent}, ARPO-8B~\cite{dong2025arpo}, DR Tulu-8B (RL)~\cite{shao2025drtulu}, RubricEM~\cite{li2026rubricem}, HOTE~\cite{piao2026hote}, DeepRubric~\cite{zhu2026deeprubric}, DecomposeR~\cite{hussain2026decomposer}, and DR-Rubric~\cite{mei2026drrubric}.

\textbf{Implementation details.} We take Qwen3-8B~\cite{yang2025qwen3} as the base model. We take NQ-open~\cite{lee2019nqopen} as the seed data and extend it into 902 training tasks and 100 validation tasks whose pass rates fall in $(r_l, r_h)$, with $r_l=0.3$ and $r_h=0.8$. These 100 tasks are used only for pass-rate filtering during training. Supervised fine-tuning after pass-rate filtering is denoted Ours(SFT). The full method runs the batch-level curriculum, task extension, and directed probing in a loop along the same weakness direction, and is denoted Ours. The teacher model and the judges for the outcome reward and the process reward are all frozen qwen3.7-max. The GRPO group size is $G=4$, the learning rate is $1\times 10^{-6}$, and the KL loss is turned off. Training has 5 epochs, each epoch has 112 steps, and the batch size is 8. At the start of each epoch of weakness probing, $|\mathcal{T}_{\mathrm{probe}}|=64$. The training and scoring prompts are in \cref{app:prompts}, and the training procedure is in \cref{app:train}.

\subsection{Main Results}
\label{sec:main}

\begin{figure*}[t]
  \begin{center}
    \includegraphics[width=\textwidth,height=0.42\textheight,keepaspectratio]{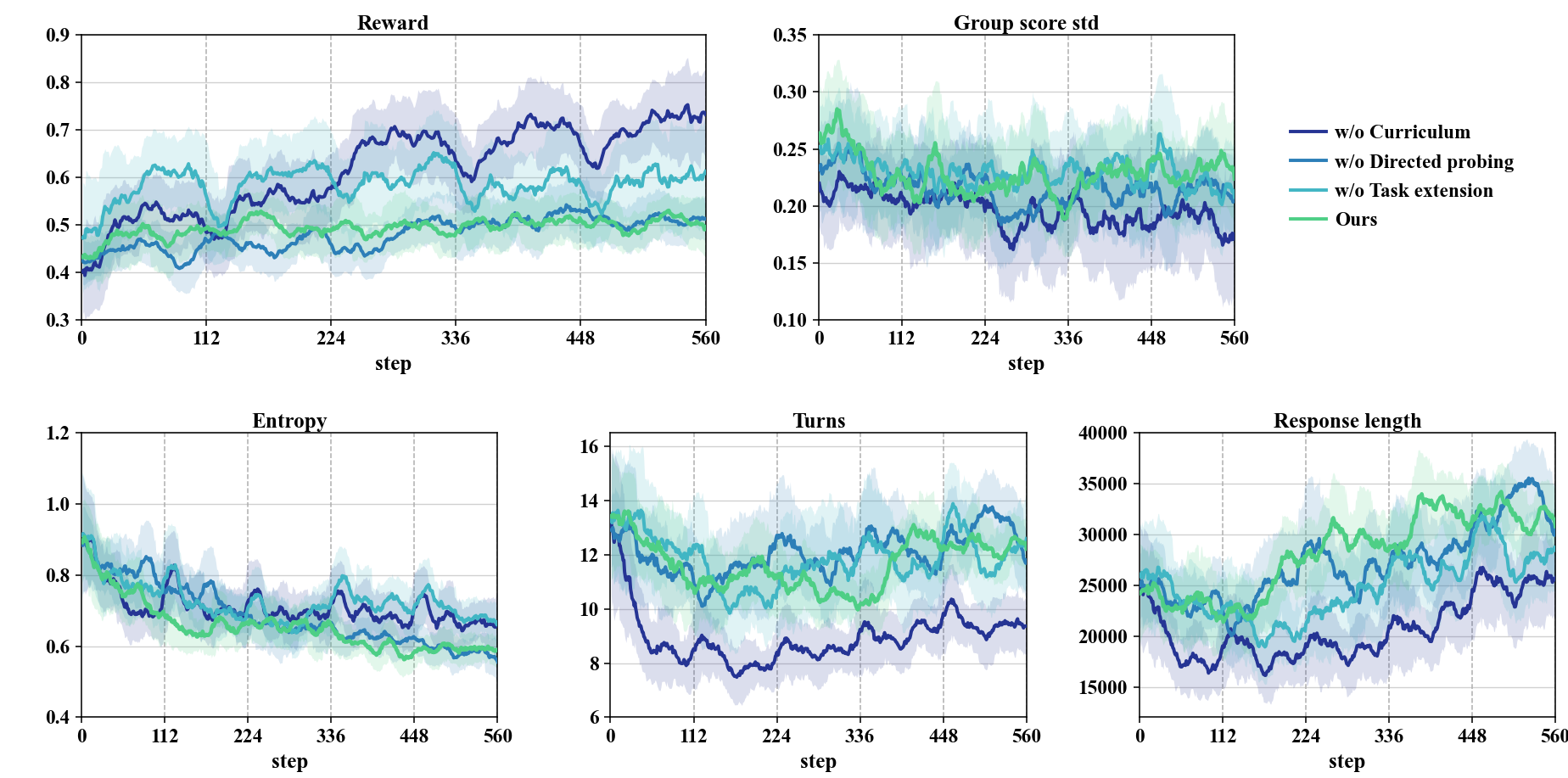}
  \end{center}
  \caption{Training curves of the four schemes: reward, group score standard deviation, entropy, turns, and response length.}
  \label{fig:train}
  \vspace{-8pt}
\end{figure*}

To check the necessity of each module, we remove different parts of the full method. w/o Curriculum runs group relative optimization with a process reward on the same initial dataset, and the tasks stay fixed. w/o Directed probing keeps curriculum learning and task extension, but does not supply the direction set $\mathcal{D}$. w/o Task extension follows prior work~\cite{shao2025drtulu,li2026rubricem} that contrasts high- and low-scoring trajectories on the same query, and is used to compare against methods that keep the query fixed and rewrite only the rubric items. \cref{tab:main} gives the main results. Relative to supervised fine-tuning, Ours improves on all six datasets. Among deep research agents of the same size, GAIA and DRB are not the best, but still reach a strong result, and WebWalker, 2Wiki, ResearchQA, and QA2DR reach the current best level. WebWalker at 78.5 exceeds qwen3.7-max at 75.6, showing that after tasks are continually extended along the capability boundary, the student policy can surpass the teacher.

\textbf{Ablation effects.} On most datasets, dropping curriculum learning, directed probing, or task extension all fall below the full method. What remains after the drop is still above Ours(SFT), so the other modules still improve over supervised fine-tuning. Removing directed probing has the largest effect, which shows that undirected extension by a large language model does not easily find the true capability gap, and a shift of the distribution can even make the result worse than a fixed dataset. One exception is GAIA. Both group relative optimization on a fixed query over the initial dataset, and task extension without directed probing, fall below supervised fine-tuning (35.0 and 32.0). After manual inspection, the lost queries are mainly formatted atomic answers such as counts, arithmetic, and prescribed fields. Tasks obtained by task extension lean toward broader deep research tasks, and they trade away the ability to compute in the required format and return an atomic answer. Rewriting only the rubric items without widening the query scope, or aiming task extension at the failure surface with directed probing, both bring the score back above supervised fine-tuning.

\textbf{Training process.} We compare four GRPO curves under the same protocol in \cref{fig:train}. On reward, w/o Curriculum uses a fixed dataset. As the step count grows, the tasks are gradually mastered and the reward keeps rising, which shows that the synthesized tasks obtained by task extension can be learned and bring a gain. w/o Task extension comes next, because although the rubric items are refined, the query difficulty does not rise with them. The training-data difficulty of Ours and of w/o Directed probing always tracks the current policy, the reward stays stable, and it remains near the middle of the curriculum band. On group discrimination, w/o Curriculum drops clearly in the third epoch and then stays low, because it has no new tasks or rubric items that can reopen the gap. The other three curves can rise again after a drop. The entropy of all four training schemes falls with the steps and stays stable near 0.6, which shows that training makes generation more stable and that collapse does not appear.

\begin{table}[t]
  \caption{Training-reward stability.}
  \label{tab:stable}
  \begin{center}
    \begin{small}
      \setlength{\tabcolsep}{2.4pt}
      \begin{tabular}{lcccc}
        \toprule
        \textbf{Method} & $\boldsymbol{\overline{\lvert\Delta\rvert}}$ & $\boldsymbol{\lvert\Delta\rvert>0.2}$ & $\boldsymbol{\sigma_{\mathrm{res}}}$ & \textbf{Gen.\ fail (\%)} \\
        \midrule
        w/o Curriculum & 0.085 & 32 & 0.077 & 2.6 \\
        w/o Directed probing & 0.059 & 1 & 0.050 & 1.8 \\
        w/o Task extension & 0.105 & 71 & 0.089 & 1.9 \\
        Ours & 0.060 & 4 & 0.052 & 0.6 \\
        \bottomrule
      \end{tabular}
    \end{small}
  \end{center}
  \vskip -0.1in
\end{table}

To check training stability, \cref{tab:stable} reports how much the reward jitters. $\overline{|\Delta|}$ is the mean absolute difference of the reward between two adjacent steps, and it measures how large the step-to-step reward change is. $\sigma_{\mathrm{res}}$ first draws the slow rise and fall with a sliding window, then measures how scattered the points are around that trend, and it measures how strongly the reward wobbles nearby. We also count the share of queries on the test set whose generation fails, such as broken format and mechanical repetition, and read training stability from the cases. Consistent with our observation on DR-Rubric, the largest jitter is w/o Task extension. Rewriting only the rubric items and leaving the query unchanged writes requirements outside the query scope into the reward, and the policy model chases the shifted reward, so training becomes unstable. Local jitter of w/o Curriculum comes next. This instability also appears at inference time. Ours and w/o Directed probing stay stable and have the fewest generation failures.

\textbf{Generation behavior.} Turns and response length reflect how generation changes during training. The turns of w/o Curriculum shorten clearly in the first epoch, then stay on short retrieval, and its responses are also the shortest. The other three schemes keep longer turns and longer answers. During training, Ours keeps recovery turns relatively low, but keeps response length relatively high. This shows that the method teaches the model to organize a more complete answer with fewer retrieval turns, which is also a key ability needed by deep research.

\begin{figure}[t]
  \begin{center}
    \includegraphics[width=0.9\columnwidth]{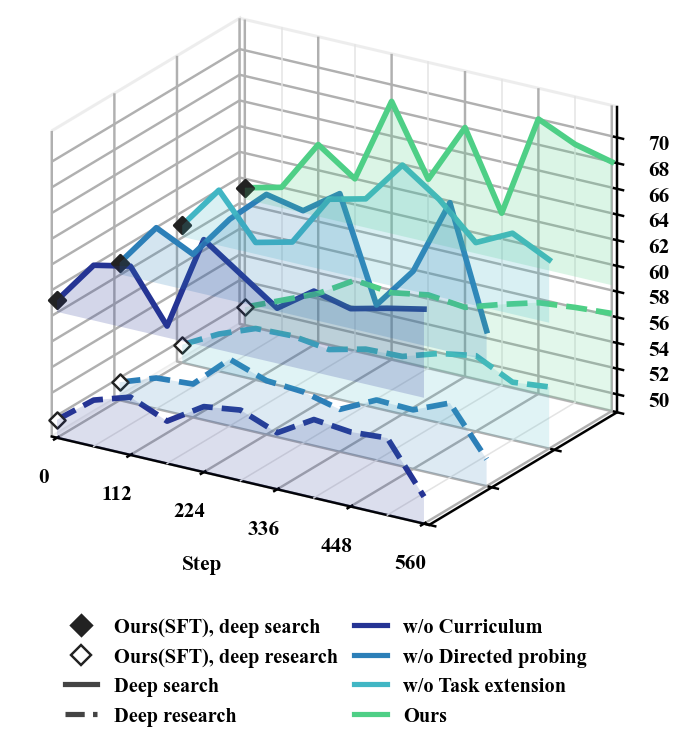}
  \end{center}
  \caption{Validation accuracy of the four schemes on deep search and deep research during training. Solid lines are deep search and dashed lines are deep research.}
  \label{fig:val300}
\end{figure}

We take 50 cases from each test set as a validation set and split them into two groups by task type. \cref{fig:val300} shows how model ability changes during training. The overall trend keeps rising. Accuracy on the deep research task type rises smoothly, while deep search is weaker, possibly because the synthesized data themselves target deep research. w/o Directed probing fluctuates the most on the deep search task type, while the other methods can recover quickly after a sharp drop. Our method mainly opens a gap on deep research in the later stage, keeps rising steadily, and the other methods flatten or fluctuate.

\begin{table}[t]
  \caption{Results of training with only the outcome advantage, under the same settings as w/o Curriculum.}
  \label{tab:orm}
  \begin{center}
    \begin{small}
      \setlength{\tabcolsep}{2.2pt}
      \begin{tabular}{cccccc}
        \toprule
        \textbf{WebWalker} & \textbf{2Wiki} & \textbf{GAIA} & \textbf{ResearchQA} & \textbf{QA2DR} & \textbf{DRB} \\
        \midrule
        63.2 & 74.3 & 31.1 & 78.5 & 28.9 & 42.4 \\
        \bottomrule
      \end{tabular}
    \end{small}
  \end{center}
  \vskip -0.1in
\end{table}

\begin{figure}[t]
  \begin{center}
    \includegraphics[width=\columnwidth]{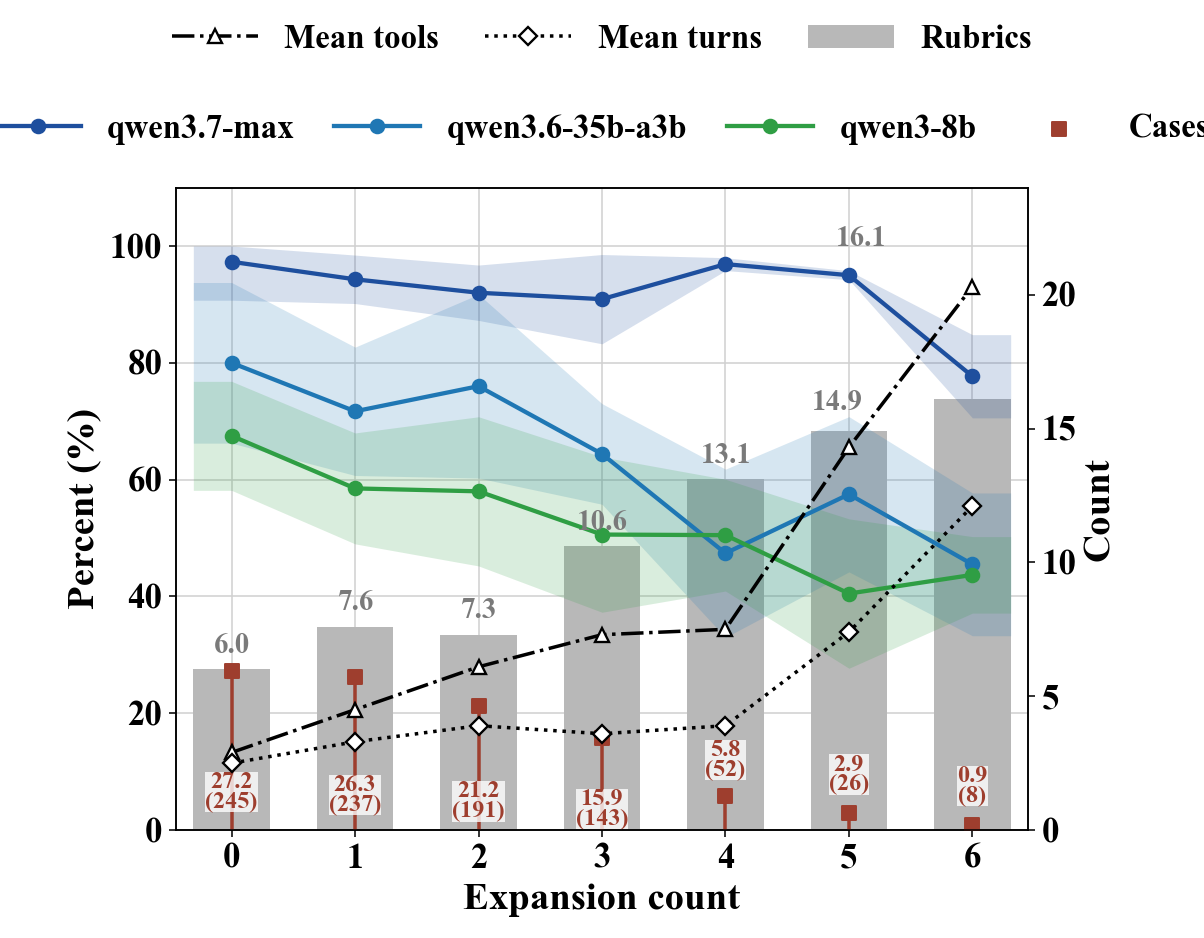}
  \end{center}
  \caption{Task-extension statistics and difficulty.}
  \label{fig:lineage}
\end{figure}

\begin{table}[t]
  \caption{Routing shares in each epoch (\%). Routing uses the group-mean pass rate: below 0.3 returns to the dataset, between 0.3 and 0.8 enters the training set, and above 0.8 enters the extension set.}
  \label{tab:route}
  \begin{center}
    \begin{small}
      \setlength{\tabcolsep}{3.2pt}
      \begin{tabular}{cccc}
        \toprule
        \textbf{Epoch} & \textbf{Training set} & \textbf{Extension set} & \textbf{Return to dataset} \\
        \midrule
        1 & 64.1 & 31.9 & 4.0 \\
        2 & 60.2 & 38.2 & 1.7 \\
        3 & 67.2 & 31.1 & 1.7 \\
        4 & 73.4 & 25.5 & 1.2 \\
        5 & 78.1 & 20.3 & 1.6 \\
        \bottomrule
      \end{tabular}
    \end{small}
  \end{center}
  \vskip -0.1in
\end{table}

\subsection{Module Analysis}
\label{sec:analysis}

\textbf{Policy update.}
To verify the process-reward assignment, \cref{tab:orm} reports training that uses only the outcome advantage as the reward. All other settings match w/o Curriculum, that is, training on fixed tasks. On every dataset, the final result is clearly worse than training with process assignment, which shows the importance of credit assignment.

For curriculum learning, \cref{tab:route} reports, in each epoch, the share of routing decisions that enter the training set, enter the extension set, and return to the dataset. The share that enters the training set rises with the epoch, the share that enters the extension set falls, and the tasks that return to the dataset stay few. This shows that the extended tasks match the capability boundary of the model, and that overly hard tasks do not pile up in the batch.

\textbf{Capability-boundary probing.} \cref{tab:probe} lists, for each epoch, the number of summarized weaknesses, the number of tasks in the previous probe set $\mathcal{T}_{\mathrm{probe}}$ that were solved, and the top 3 weaknesses. At the start of epoch 1 there is no previous probe set. In later epochs the number of weaknesses first rises and then falls. As data are extended toward the weaknesses and the policy is updated, the number of cases solved by the next round of training gradually falls. One reason may be that model behavior gradually becomes fixed. Another is that hard cases may gradually accumulate. From the content of the weaknesses, training moves from explicit coverage gaps to fine-grained accuracy deviations, which shows that the direction of ability gain becomes more specific as training continues.

\begin{table*}[t]
  \caption{Probe updates and the top 3 weaknesses from epoch 2 to epoch 5.}
  \label{tab:probe}
  \begin{center}
    \begin{small}
      \begin{tabular}{cccp{0.68\textwidth}}
        \toprule
        \textbf{Epoch} & \textbf{Weaknesses} & \textbf{Solved} & \textbf{Top 3 weaknesses} \\
        \midrule
        2 & 9 & 28 & (1) Cannot cite a specified source accurately, and often drops the author, year, or name.\newline (2) Long answers do not cover the fact list, especially proper names, places, counts, historical endpoints, numbers, and stage terms.\newline (3) Multi-turn tool use and long-chain generation are unstable: format errors, truncated thinking, or early stopping, and the answer is empty or is cut off before the write-up ends. \\
        3 & 8 & 20 & (1) When the query lists several fact points, the answer does not cover them one by one, and retrieved content is often left out of the final answer.\newline (2) Explanation and comparison stop at listing or summarizing, and do not state the mechanism, the cause, or the difference among options.\newline (3) Cannot cite the specified author, year, and title as the query requires, and often substitutes a nearby source or drops the specified source. \\
        4 & 15 & 6 & (1) On professional tasks that need a citation or data, the model hallucinates, fabricates data, and produces garbled text.\newline (2) Cannot bind a specified source to the corresponding finding, and often drops the specified author, year, and concrete finding.\newline (3) Cannot locate a specified time point or visual object in video, image, and transcript. \\
        5 & 7 & 3 & (1) Key facts already in the retrieval results are not stably written into the final answer.\newline (2) Expansion of a specified object is not detailed enough, and mechanism, scope, or steps are compressed into a summary or a single value.\newline (3) Numbers are computed wrongly: the computation endpoint is wrong, the same number is stated inconsistently, or the comparison conclusion is reversed. \\
        \bottomrule
      \end{tabular}
    \end{small}
  \end{center}
  \vskip -0.1in
\end{table*}

\textbf{Task extension.} \cref{fig:lineage} reports, for the 902 original tasks in Ours training, the number of consecutive extensions of each task and the corresponding evaluation. As training proceeds, 72.8\% of the cases go through at least one extension, and 3.8\% of the cases extend at least once in every epoch. We take these cases and evaluate difficulty with three models of different sizes. The overall trend is a gradual decline, which shows that task extension can keep continuity of difficulty. qwen3.7-max keeps a high pass rate in the first few rounds, which shows that the extended tasks remain solvable. As the number of rubric items grows, the model needs more turns and tool calls to finish the harder task. In one typical case, after 5 extensions, qwen3.7-max used at most 54 tool calls and 28 turns of thinking and generation to finish the task with a full score. The 35B model also spent effort (25 retrievals and 12 generation turns), but did not use the retrieved content well and scored only 0.2. The 8B model confidently used 1 retrieval and 2 generation turns, treated the task as finished, and answered a different query with a score of 0.

\begin{figure}[t]
  \begin{center}
    \includegraphics[width=0.98\columnwidth]{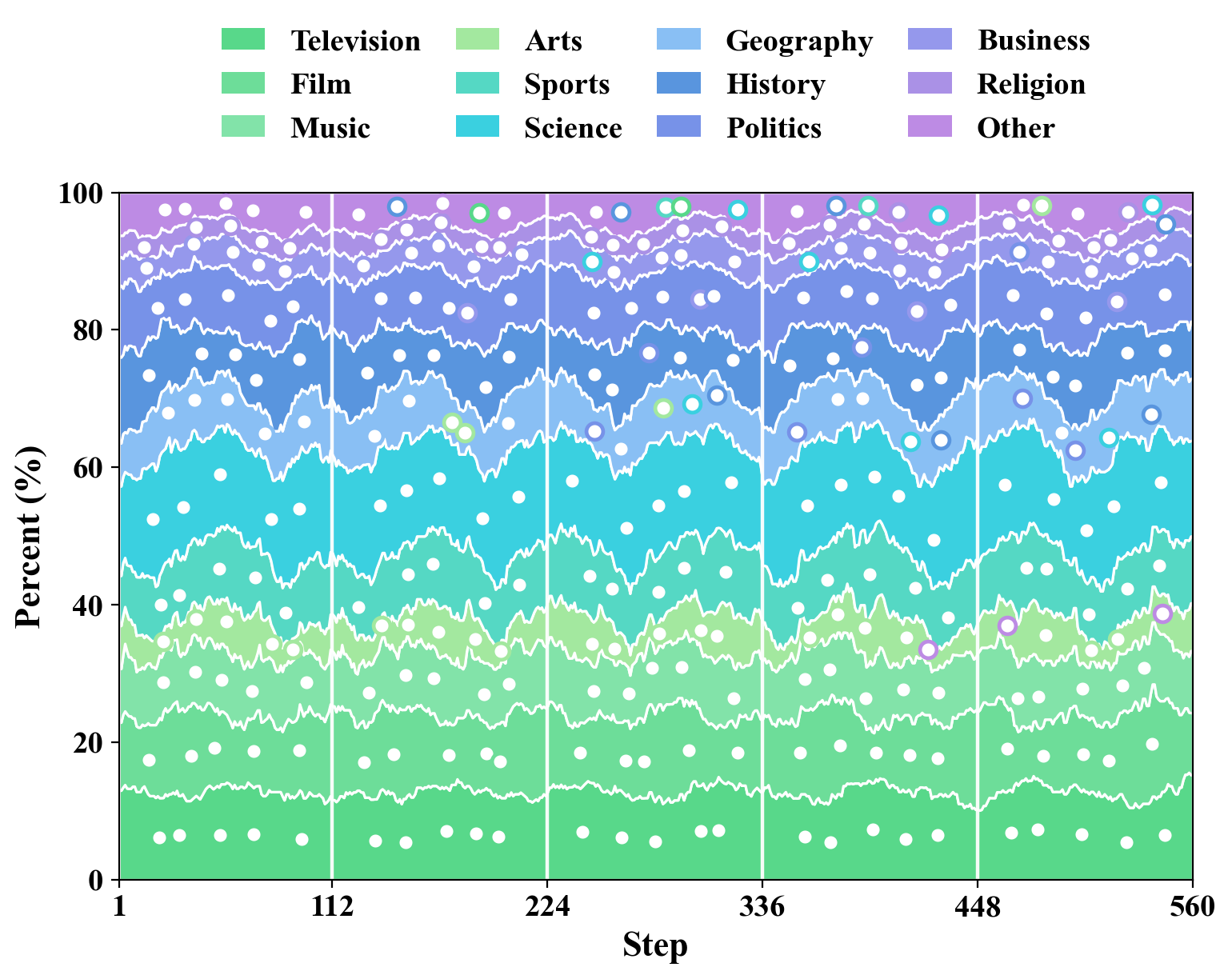}
  \end{center}
  \caption{Domain shares and domain changes of extended tasks.}
  \label{fig:domain}
\end{figure}

\cref{fig:domain} reports the domain distribution during training, and whether sampled tasks stay in the original domain. The background waves give the share of each seed-query domain in the training samples of Ours from step 1 to step 560. The total variation of the domain distribution between epoch 1 and epoch 5 is 0.020, and the share change of each single domain is within 1.0 percentage point. The points overlaid on the waves are 5 extended tasks sampled from each domain, and they show how those tasks change during training. Most tasks keep the same domain, which shows continuity of the data distribution under our method.

To measure the quality of the synthesized tasks, we randomly sample 100 extended cases for checking. The checking criteria and the checking prompts are in \cref{app:audit}, and \cref{tab:audit} gives the binary rule for each check item. Three models score the cases separately. \cref{tab:quality} lists, for each check item, the share of cases that each model scores as 1. Most items stay between 97\% and 100\%, and every sampled case is judged as testing deep research. The lowest item is whether the extended task is harder than the original, at 98\%, 95\%, and 90\%. The sampled extensions are therefore mostly usable for training.

\begin{table*}[t]
  \caption{Quality check of 100 extended tasks. Each cell is the share scored as 1.}
  \label{tab:quality}
  \begin{center}
    \begin{small}
      \begin{tabular}{lccc}
        \toprule
        \textbf{Check item} & \textbf{qwen3.8-max} & \textbf{Claude Opus 5.6} & \textbf{Gemini 3.1 Pro} \\
        \midrule
        The task is meaningful & 100\% & 100\% & 99\% \\
        The task tests deep research & 100\% & 100\% & 100\% \\
        Harder than the original task & 98\% & 95\% & 90\% \\
        Solvable with a fairly clear answer & 100\% & 100\% & 98\% \\
        The rubric is checkable & 100\% & 99\% & 100\% \\
        The rubric does not go beyond the query & 100\% & 99\% & 97\% \\
        The rubric does not omit key points & 98\% & 99\% & 100\% \\
        \bottomrule
      \end{tabular}
    \end{small}
  \end{center}
  \vskip -0.1in
\end{table*}

\section{Related Work}
\label{sec:related}

Deep research reinforcement learning needs to keep discrimination in the group during training. Whether the tasks become harder during training decides where that discrimination comes from. On this point, existing work falls into three layers: the query and the rubric both stay unchanged, the query stays unchanged and only the rubric is rewritten, and the query becomes harder together with the policy.

\textbf{The query and the rubric both stay unchanged.} Retrieval question answering with a standard answer can use final-answer matching as the reward, and the training tasks stay as they are~\cite{jin2025searchr1}. Open-ended long answers instead use the rubric-item pass rate and run the relative update in the group on a fixed query set~\cite{shao2025drtulu,li2026rubricem,shao2024deepseekmath}. Filtering by scores in the group can drop overly easy or overly hard samples, while the training tasks themselves stay unchanged~\cite{bae2025onlinefiltering,yu2025dapo}. QUEST first synthesizes training tasks with rubric trees by a frozen large language model, then trains on this fixed set of tasks~\cite{xie2026quest}. DeepRubric first builds an evidence tree, writes an aligned query and rubric together, and then trains on the constructed query set~\cite{zhu2026deeprubric}. DecomposeR trains planning and answering separately on a given query~\cite{hussain2026decomposer}. After a task is mastered, the scores of trajectories on the same task pack into the high band, and the relative group signal becomes weak after mastery.

\textbf{The query stays unchanged, and only the rubric changes.} DR Tulu keeps the training queries unchanged and revises the rubric items from the trajectories by adding and filtering them~\cite{shao2025drtulu}. RubricEM updates the rubric during staged execution and feedback~\cite{li2026rubricem}. DR-Rubric repeatedly generates rubrics on the same batch of queries~\cite{mei2026drrubric}. HOTE updates the rubric on the original training tasks by a judge~\cite{piao2026hote}. When the query stays unchanged and the rubric keeps being refined, the new rubric items often write in facts that the query does not require, and the reward becomes an excessive demand on the original task. Answers grow longer, score gain does not rise, and later rounds even lead to collapse~\cite{shao2025drtulu,piao2026hote,mei2026drrubric}.

\textbf{The query becomes harder together with the policy.} When the query and the policy become harder together, existing methods handle deep search tasks with standard answers. After the answer is fixed, one can first build a graph, a tool chain, or a database, clarify the relations among entities, and then raise difficulty by tracing the reasoning chain backward. Search Self-play lets the same model both write queries and solve them, generates deep search tasks with standard answers, and verifies them with retrieved documents in the proposer trajectories~\cite{lu2025searchselfplay}. Cirrus builds an evidence graph from Wikipedia hyperlink pages, synthesizes multi-hop search tasks from the retrieval results of the current policy, and after the policy is updated, uses the same policy to filter and rewrite harder tasks~\cite{miao2026cirrus}. WebRL expands new web tasks from failed instructions~\cite{qi2025webrl}. CoEvolve synthesizes new tasks in application-operation and function-calling environments from forgetting and uncertainty signals~\cite{yang2026coevolve}.

For open-ended long-horizon tasks of deep research, there is no single standard reference answer, and the model's reasoning path cannot be confirmed in advance, so difficulty cannot be raised by clarifying the relations among entities beforehand. Existing methods therefore train a separate question model to write a new open-ended query and rubric according to the current answering model's performance. ARISE-RL trains a Generator, writes a new query and a new rubric in pairs according to the intermediate pass rate of the current Solver, and uses tool observations to constrain rubric items that depend on tools~\cite{zhang2026ariserl}. HOTE trains a proposer, replaces half of the original tasks at each step with newly written open-ended research tasks, and continues to update the rubric~\cite{piao2026hote}. This paper proposes task extension, which uses extra information brought by the environment so that the query and the rubric items are rewritten together. The method lets the model keep improving along the capability boundary, keeps continuity of the data distribution and of difficulty, and does not train a dedicated question model.

\section{Conclusion}
\label{sec:conclusion}

After a task is mastered, deep research reinforcement learning loses discrimination in the group, and rewriting only the rubric items then writes facts that the query does not state as new conditions. This paper uses unused items from the trajectories to rewrite the query and the rubric together, and extends the task along the capability boundary. On Qwen3-8B, relative to supervised fine-tuning, all six datasets improve, and among models of the same size the method reaches the current best result on WebWalker, 2Wiki, ResearchQA, and QA2DR. For open-ended deep research to keep discrimination, the query and the rubric must both follow the capability boundary. Follow-up work can turn the check of unused items into an executable check, and test the performance of a larger base on these tasks.

\bibliographystyle{icml2027}
\bibliography{references}

\FloatBarrier

\appendix

\section{Training Prompts}
\label{app:prompts}

During training, the policy model, the outcome judge, the process judge, the weakness-aggregation model, and the task-extension model all use frozen prompts. The original prompts are listed below in call order. Fields in brackets are filled at runtime with the current task, trajectory, or scoring result of that call.

\subsection{Policy-Model System Prompt}

{\scriptsize\begin{verbatim}
# Role
You are a deep research assistant. You reach the
final answer
through multi-turn retrieval and thinking.

# Tools
You can use `tavily_search` for web retrieval. Split
the query into
keywords (entities, time, terms, synonyms) and
retrieve in parallel.

# Procedure
1. Stay professional, rigorous, and factual. Write
the conclusion
from the retrieval results. If you do not know or
cannot answer, say
 that you do not know.
2. If retrieval fails or the results conflict,
search again with
different keywords or scope.
3. Do not call the same tool again with the same
arguments.

# Output
- Mark the evidence source of key conclusions.
\end{verbatim}}

\subsection{Outcome-Reward Scoring Prompt}

The outcome judge scores whether each rubric item is passed, using only the final write-up. Retrieval results are used only to judge ``retrieved but not written''.

{\scriptsize\begin{verbatim}
You are a scorer. Judge, rubric item by rubric item,
whether each
checkpoint has been covered by the "final write-up"
below. Thinking
and JSON (including reason) are both in English.
Pass/fail is judged only from the final write-up.
Retrieval results
must not be used to judge a pass. Only when the
retrieval results
already contain the concrete fact of that point, and
the write-up
did not use it, mark unused_retrieved=true and judge
as not passed.

## Checkpoints
[
  {
    "id": "c1",
    "content": "[rubric item]"
  }
]

## Agent final write-up
[final write-up]

## Retrieval results (used only to judge "retrieved
but not
written". They cannot replace the write-up)
[retrieval results]

## Judgment

First check whether the whole write-up has
collapsed. You must read
from the beginning to the end, and not only look at
whether the
opening looks like a paper. If any of the following
appears, then
**all checkpoints are judged as not passed**
(passed=false,
unused_retrieved=false, reason writes
degenerate_writeup). Do not
give any rubric item a pass because the opening
still has a decent
paragraph.

Collapse cases:
- Repeated rewriting: the later half has a large
loop of box-drawing
 / ASCII figures (repeated lines of | - and
similar), or the same
paragraph / the same line appears almost unchanged
again and again,
stretching the length.
- Fabricated references: fake footnotes ([^118] and
similar numbers
that roll to a large index), a fake author+fake
title list, or
customer-service continuation (Would you like me to
proceed /
whether to expand into a survey).
- The write-up is empty.
- Large stretches of garbled text, incoherent
language, or
meaningless output.

Not collapse:
- A small amount of repeated content.
- The think block is not closed, but the language is
fluent.

Only when the write-up has not collapsed, enter the
rubric-item
judgment below.
Each checkpoint is judged pass/fail independently.
Check whether the
 write-up states the concrete content required by
that point.
Restating the original sentence is not required.
- **Pass**: the key fact is already written in the
final write-up
and the meaning is correct (synonymous rewriting,
splitting,
lists/tables are allowed. Giving the components so
that a reader can
 directly derive the conclusion also counts, such as
"45 states + DC
 + Puerto Rico + USVI" -> "48 jurisdictions in
total").
- **Fail**:
  - Only touches the same theme, but does not give
the concrete
entity/type name/number/clause/date required by the
checkpoint (for
example, if "statutory retirement age 64" is
required, writing only
"French pension retirement age" does not count).
  - The checkpoint asks for a classification/type,
but the write-up
uses another self-made framework, or a parent
survey, and does not
write these types/definitions one to one.
  - The checkpoint names a work or a finding, but
the write-up never
 states the core fact of that work (reference format
is not
required, but the fact itself must be written).
  - The retrieval results already contain the
concrete fact/type
name/number of that point, but the final write-up
does not write it.
- Adjust the strictness of the judgment from the
emphasis in the
checkpoint:
  - If a fact is emphasized without deliberately
emphasizing a URL
or a word, do not deduct for a missing URL or for
not writing a
special item such as the full paper name, URL, or
term.
  - If the query and the checkpoint specifically
require a URL or a
paper, a term, and so on, then it must be mentioned.
If it is not
mentioned, judge as not passed.

## Output JSON only
{
  "results": [
    {
      "id": "must match the input checkpoint id",
      "passed": true,
      "unused_retrieved": false,
      "reason": "one sentence in English: covered in
the write-up /
missing / retrieved-but-unused / other framework /
degenerate_writeup"
    }
  ]
}
\end{verbatim}}

\subsection{Process-Reward Scoring Prompt}

The process judge assigns a discrete score $a_s\in\{-1,-0.5,0,0.5,1\}$ to each assistant turn. The final write-up is not scored in this step.

{\scriptsize\begin{verbatim}
You are the "retrieval-step advantage" scorer of a
search-agent
trajectory.
Score every assistant turn listed below, whether or
not it has
tool_calls.
The list does not contain the final write-up. Do not
score the
writing of the final answer.
Do not care whether the final write-up later used
this evidence.
One score per turn. Parallel tool calls share one
score, judged by
the net progress of the whole turn.
A turn with no retrieval query and no tool return:
only look at
whether the text of that step advanced the task. Do
not give a
positive score if there is no new retrieved fact.
Thinking and JSON (including reason) are both in
English.

## Task query
[task query]

## Optional rubric hint (not a rigid checklist)
[
  {
    "id": "c1",
    "content": "[rubric item]"
  }
]
Treat it only as a soft hint of "what this query
cares about". Do
not require numbers to match character by character
or
field-by-field alignment. A new fact that can answer
the query must
actually appear in the retrieval results before it
counts as
progress.

## Assistant turns (in time order)
Each turn contains: step index, a model-reasoning
snippet, content,
whether there are tool_calls, the search query, and
the full tool
return.
[
  {
    "step": 1,
    "content": "[content of that turn]"
  }
]

## Scoring method
For each turn, look only at: relative to the
retrieval results of
earlier turns, whether this retrieval query and
return moved
answering this query forward.
Even if the rubric does not list it, if you think it
helps answer
this query (for example the answer would be more
complete), you
should still give a positive score. Conversely, if
it harms
answering this query, you should give a negative
score.
Give credit only to **new information that can be
written out** from
 this step's retrieval results. Dates, standards,
comparisons, and
mechanisms that did not appear in the retrieval
results cannot be
filled in by reasoning and then credited. If the
query names a paper
 or a term but the retrieval results have no
corresponding fact, it
cannot be credited.
Before giving a positive score, first check earlier
retrieval
results: if the same object, the same judgment, or
the same answer
has already appeared, this step is not the "first"
time. A retrieval
 query that highly repeats an earlier turn (the same
intent with a
little rewording) is also a confirmation search.
Parallel calls share one score: look at the net
progress of the
whole turn. If the retrieval results have already
locked the correct
 object for the first time or given a usable answer,
even if one
parallel call drifted, still give a positive score
by net progress.
Progress: fills a still-missing different facet. Or,
on the same
facet, fills a finer field that answering still
lacks and that
earlier retrieval results did not have (fact,
number, named subject,
 accurate rule, mechanism, distinguishing clue).
Ruling out a wrong
answer, correcting wrong search content, and similar
cases also
count.
No progress: restating an existing claim at the same
grain,
switching sources to support a known claim, pure
rewriting,
confirmation search, repeated query.

## Score levels (A can only be -1, -0.5, 0, 0.5, 1)
- **-1** (label=bad)
  The whole turn locks the task onto the wrong
entity/object/event,
or keeps digging along an object that has already
been locked
wrongly.
  The retrieval query has the same intent as an
earlier turn
(repeated query / almost unchanged).
  If the retrieval direction still faces the query
and only returns
noise/empty results, do not score -1 for that reason
alone (use -0.5
 or 0).
- **-0.5** (label=somewhat_bad)
  Same-grain confirmation/re-search of an existing
claim, switching
sources to support a known claim, restating the same
claim. Or most
returns have almost no new useful content. Or more
effort on a clue
that has already drifted.
- **0** (label=neutral)
  Not much new progress, and no clear waste or
drift: weak
rewriting, useful and noisy content mixed, net
progress about zero.
  Making already appeared content more vivid or more
complete,
without filling a still-missing field, should not be
scored
positive.
- **+0.5** (label=somewhat_good)
  Real progress, but not the key first break on that
facet: fills
another still-missing facet. Or, on the same facet,
fills a finer
field that answering still lacks and that earlier
retrieval results
did not have.
  The reason may use only fields that newly appear
in this step to
support the score. A facet that has already been
unlocked cannot be
used again as the basis of +0.5.
- **+1** (label=good)
  The retrieval results of this turn make new
progress on a part
that is still severely missing: the first lock on
the correct
object, the first usable answer to an unanswered
sub-query, or
filling a decisive missing mechanism/distinction.
  "First" must be true relative to earlier retrieval
results. If
that facet, that judgment, or that comparison has
already appeared
in earlier retrieval results, even if this step
writes it more
completely, it is no longer +1.

If you hesitate between two levels, choose the more
conservative
one.
The reason must state clearly: relative to earlier
retrieval
results, what newly appeared in this step's
retrieval results. Do
not write facts that are not in the retrieval
results.

## Output JSON only
{
  "results": [
    {
      "step": 1,
      "a": 1.0,
      "label": "good",
      "reason": "intended target. What is new vs
earlier tools.
Unlock / new-aspect / finer-detail / repeat / waste"
    }
  ]
}
The label must use
{"bad","somewhat_bad","neutral","somewhat_good","goo
d"}, and
correspond to a.
\end{verbatim}}

\subsection{Weakness-Aggregation Prompt}

At the start of each epoch, weaknesses are aggregated from the scoring reasons of rubric items that did not pass on the probe set, and the corresponding query-writing or evaluation direction is written.

{\scriptsize\begin{verbatim}
Below are scoring results after the model answered.
Under each case,
 the places that were not done well in each rollout
of that query
and the scoring reasons are listed. The queries come
from different
deep research tasks, and the scoring method need not
be the same.
Please cluster only from these scoring reasons, and
judge what
ability the model still lacks.
weakness must be written as "the model still cannot
...": name which
 ability is lacking, and how this ability gap shows
up in these
reasons.
Write the ability at the layer that the reasons
themselves can
support, and do not guess one more layer of cause
above that. When
the reasons only say not written, missing, or not
mentioned, write
the ability gap from the kind of content named in
the reasons, and
do not rewrite it as retrieval, integration, or
another mechanism
that the reasons do not contain.
A case is assigned to a class only if this case's
own reasons
already contain this ability problem. Do not group
cases together
only because they all failed, or because they all
contain generic
words such as "not mentioned", "missing", or
"incorrect". Write
different failure modes separately, and do not merge
them into one
class in order to collect more cases.
Multiple weaknesses may be output, one class each.
For each class,
list separately which cases it appears in. Each
quote must be a
contiguous span of original text from some reason of
that case, and
this span itself must show this class of ability
problem. Do not cut
 only "does not state", "missing", "not mentioned",
or "incorrect",
which cannot distinguish the cause.
For each class, also write how_to_ask: write what
kind of query to
write, or what kind of evaluation criterion to
attach. You may write
 only the query, only the evaluation criterion, or
both. One or two
sentences. Do not write a full query, and do not
write steps for the
 answering model. Aim at the failure that repeatedly
appears in the
reasons of this class, and name the object that
should appear in the
 query, or the object that the evaluation criterion
should check. Do
 not write only "improve accuracy", "check the
result", or "cover
the requirement", which do not name an object.
Do not ask again, in the original form, the
requirement that was
missed, and do not switch to a theme that did not
appear in the
reasons.
The JSON below only illustrates the sentence
pattern. Do not copy
the weakness content in it.
Output JSON only:
{
  "clusters": [
    {
      "weakness": "the model still cannot ... (write
only the
missing ability, do not write which requirement was
missed)",
      "how_to_ask": "write a class of queries that
contain this
failure object, or write an evaluation criterion
that checks whether
 this object is handled correctly",
      "cases": [{"case": 1, "quote": "contiguous
original text from
the reason"}]
    }
  ]
}

[For each case: the query, the total score of each
rollout, the
retrieval count, the final-answer length, and the
rubric items that
did not pass with scoring reasons]
\end{verbatim}}

\subsection{Task-Extension Prompt}

The extension model writes a harder next query from the current query, the current rubric, and the trajectories, and rewrites the rubric at the same time. If the query cannot be made harder inside the rules, it returns stop.

{\scriptsize\begin{verbatim}
You are a task-evolution assistant (Challenger).
From one or more
trajectories of this round, write the next-round
query (harder than
the current query) and the rubric that changes with
the query, in
one pass. Thinking and JSON are both in English.

## Input
Current query:
[current query]

Current rubric:
{
  "checkpoints": [
    {
      "content": "[current rubric item]"
    }
  ]
}

Exploration trajectories (retrieved by Explorer on
the current
query):
[exploration trajectories]

## Procedure
1. See clearly what the current query / current
rubric have already
asked. From the trajectories, find facts that they
do not include
but that have already been verified.
2. According to [query-writing rules], select
information related to
 the current query theme, and write the next-round
query from it (it
 must be harder than the current one). Prefer
deepening in depth,
then deepening in width. Hide entity is not
required: when the
current query already names the object, do not erase
the proper name
 in order to make it harder.
3. According to [rubric-rewriting rules], rewrite
the rubric for the
 new query: add what the query added, and change
what the query
changed. Then decide from the query which fine
points must be
answered and which can be relaxed.
4. According to [return format], return the result
in the required
format (or stop writing a query). Thinking and JSON
are both in
English.

## Rule 1: query-writing rules
When the requirements are satisfied, write the full
next-round
query.
If all requirements cannot be satisfied, do not
force a new query.
Output the stop result according to [return format],
and do not
continue the later steps.

Hard requirements:
1. **The new query must ask a solvable question that
the current
query has not asked**. These facts do not directly
answer the
current query. They are related information found
along the way, and
 they will be added to the rubric as new
checkpoints.
  - Not asked: find a question that the previous
query does not
involve (or that the rubric does not answer). Only
synonymous
rewriting, or hiding the answer name while still
asking the same
thing, does not count as harder.
  - Solvable: the key fact must already appear in
the retrieval or
the answer of at least one trajectory, so that the
query is
guaranteed to have an answer. Do not write a query
whose facts
appear in none of the trajectories, and do not
fabricate.
2. **The answer is objective, unique, unambiguous.
Both short
entities and long answers are welcome**. Do not
fabricate. Only ask
a question whose answer has already been found.
   - Every question must have a unique correct
answer: missing it
should not score. If another entity/related wording
could still
score, do not add this question. For example, "Who
played the
heroine?" without saying in which film can have many
answers. Do not
 add such a question.
   - **Both short facts and answers of several
sentences are
welcome**: do not, in order to keep uniqueness, ask
only date/age
strings that can be matched exactly, which would
turn the query into
 several fill-in blanks. As long as there is a
checkable or commonly
 accepted answer, it is fine, such as the setting of
a work, the
best-known catchphrase, or the chapter division and
content of a
well-known literary work. Professional or in-depth
analysis
questions may use several sentences as the answer
(corresponding to
several checkpoints). Prefer adding such questions,
such as
analyzing from climate why this winter in China is
especially cold,
or the causes of a US economic recession. Unique
answer means the
answer is objective and unambiguous, not that it
must be a strictly
matched string.
   - Distinguish from open-ended questions that have
an objective
answer. Never ask a subjective question. Do not ask
questions such
as whether something is good or what you think,
which differ from
person to person and do not have a commonly accepted
answer.
3. **Choose a suitable harder direction from the
query, keep it
under the same large question, and do not change the
theme**:
continue asking around the same object domain /
event chain, and do
not stitch unrelated short facts into a new query.
[Harder modes]
prefer depth, then width. Hide entity has extra hard
gates, and if
they are not passed, do not use it (deepen with the
name kept, or
stop):
   - **Deepen in depth (preferred)**: the previous
hop is the basis
of the next hop, and the next question must depend
on the previous
hop. When writing the query, hide the current query
inside the new
query, so that the model must first answer the
current query before
it can answer the new query. The following are two
common dependency
 relations. Other dependency relations may also be
added.
    - **The previous hop as the locating basis**: do
not write the
already found intermediate answer into the query as
a known premise,
 and do not ask the previous hop again as an
independent fill-in.
      Current: "What is the strait between
Madagascar and mainland
Africa?" -> already found to be the Mozambique
Channel, and the tool
 response also mentions that the narrowest point is
about 422
kilometers (although this was not asked).
      Positive: "How wide is the narrowest point of
that strait
between Madagascar and mainland Africa?": first
locate the strait,
 then answer the width.
      Negative: "How wide is the narrowest point of
the Mozambique
Channel?": the intermediate answer is written into
the query, and
the hop is gone.
      Negative: "What is the strait between
Madagascar and mainland
Africa, and how wide is its narrowest point?":
this becomes two
independent fill-in blanks, not deepening but a
platter.
    - **The previous hop as the explanation basis**:
keep the
previous hop, then ask "why / how it formed", an
explanation that
depends on that fact.
      Current: "What happened to the gold price in
2025?" -> already
 found how the 2025 gold price changed, and also
found the reason.
      Positive: "Why did the gold price change in
2025?": one
needs first to find how the gold price changed, then
explain the
reason.
      Negative: "What happened to the gold price in
2025? Why?":
the reason is asked without first finding how the
gold price
changed, so the query becomes several fill-in
blanks.
   - Deepen in width: still the original question.
Take in a new
facet that is already in the trajectories and
belongs to that
question. Keep the query as a parent question, and
the old facet
must remain in the query meaning.
    Current: "What is the difference in statutory
retirement age
between the French and German pension systems?" ->
already found
France 64 and Germany 65, and the trajectories also
contain
differences in benefits and expiry time.
    Positive: "What are the differences among
statutory retirement
age, benefits, and expiry time in the French and
German pension
systems?", then collapse the several facets into the
parent wording
"the differences between the French and German
pension systems from
several facets".
    Negative: drop the France-Germany pension
comparison and ask
about one country's medical reform.
    Negative: drop the age comparison and ask only
one benefit
clause.
    Negative: continue listing retirement age /
contribution /
covered population as a string of fill-in blanks in
the query.

    Current: "How do gasoline cars and electric cars
compare?" ->
the current rubric already has purchase cost and
range. The
trajectories also found charging convenience,
maintenance, and
energy use, which are not in the rubric.
    Positive: keep the parent query "in which facets
are gasoline
cars and electric cars different?". Only add
checkpoints such as
charging convenience, maintenance and energy use,
and residual value
 in the rubric. Do not rewrite the query as "how do
cost, range,
charging, maintenance, and energy use each differ".
    Negative: split the parent query into a string
of fill-in
blanks, "how large is the cost gap, how large is the
range gap, is
charging convenient".
    Negative: drop the existing cost/range facets
and instead dig
into one charging-station policy.
   - Hide entity: describe the object with several
indirect
attributes, do not write the proper name in the
query, and let the
answerer first locate and then answer the later
part. This is
allowed only when the constraints can **uniquely
lock** the target.
The main path of making the query harder is to ask
mechanism/consequence/comparison of an **already
named object**,
rather than turning a simple fact into a riddle.
    - **A proper name already written in the current
query
(person/work/event/place/institution) must be kept**
(an official
alias is allowed. Do not delete it and replace it
with "this island
/ that song / that hurricane"). Positive: current
"who did Puerto
Rico belong to before the U.S." -> "How did Puerto
Rico's name
change from its indigenous name through Spanish rule
into early U.S.
 administration?": still names Puerto Rico, only
deepens.
Negative: "How did the name of the island evolve...".
The proper
name is gone, and the answerer can only ask which
island.
    - **Uniqueness self-check (must pass before
hiding. If it does
not pass, do not hide the entity)**: suppose a
careful retriever
searches only with the locating phrases in the
query. The target
must be the unique reasonable hit. If a more famous
object of the
same name, same year, or same class is also likely
to rank first,
hiding is forbidden. List 1-2 strongest distractors
in mind and
explain how the query rules each of them out one by
one. A single
superlative / "the most ... since" is usually not
enough: a later
event may make a distractor a closer match.
      Negative: current query asks the lowest
pressure of Hurricane
Irma -> hide as "the Atlantic hurricane in 2017 with
the lowest
central pressure since Dean" -> Maria (908) is a
closer match than
Irma (914), and the clue is not unique.
      Negative: current query asks the heroine of
Stone Sour *Say
You'll Haunt Me* -> hide as "the MV with a 1972
Plymouth Barracuda
and the ending What did you see?" -> Heart's
*Barracuda* is more
famous.
      Negative: current query asks Ace's *How Long
Has This Been
Going On* -> drop the band/year and keep only the
song title ->
Eagles / Gershwin of the same name are hotter.
      Negative: current query asks details related
to "the last
state to join the union" -> use "the last territory
to vote on
statehood" without writing Hawaii -> common sense
locks onto Alaska.
      Negative: current query asks "who grows the
most coffee" ->
hide as "the country that led global production for
150 years"
without writing Brazil -> marketing fame locks onto
Colombia.
    - A positive example that is allowed to hide:
several **mutually
 independent** constraints that, after conjunction,
can rule out
distractors, and the query still marks the domain
(which kind of
series / which kind of event / which discipline), so
the answerer
need not first guess "what query this is". For
example, "How many
episodes does the series have that occasionally
breaks the fourth
wall, has a selfless ascetic in the background,
aired in the
1960s-1980s, and has fewer than 50 episodes?": the
domain is
series, and the constraints after conjunction point
to one series.
Do not imitate this positive example to **delete a
proper name
already in the current query**.
    - Do not use an easily confused superlative from
the rubric as
the unique locator. If the previous query already
named the object,
the collapsed large query should still name it: "the
capital, area,
and origin of the country name of China" can be
collapsed into "how
the country name of China came about". Do not
rewrite it as a riddle
 that does not write "China" and only piles
capital/area.
4. Keep the theme closed. Without losing any
sub-question, collapse
into **at most two parent questions (judge the
number of questions
by meaning, not by question marks)**. A platter of
several small
questions is forbidden:
   - When deepening in depth, include by a main line
or by
implication, to test the model's ability to handle
multi-hop
questions. For example, "What is the strait between
Madagascar and
mainland Africa, and how wide is its narrowest
point?" is two
questions, but "How wide is the narrowest point of
that strait
between Madagascar and mainland Africa?" is one
question with
multi-hop depth. For example, "How many Twitter
followers did Elon
Musk have in 2010? In 2017? In 2023? Which events
changed his
follower count? Especially the important events in
2023?" is 5
questions, but "Sort the change of Elon Musk's
Twitter follower
count by time and important events" is one question
with depth.
   - After deepening in width, when there are
several facets, close
them with one parent question, to test whether the
model decomposes
a large question completely. For example, "What are
the differences
among statutory retirement age, benefits, and expiry
time in the
French and German pension systems?" can be
simplified directly to
"the differences between the French and German
pension systems from
several facets". "Who is the author of The Count of
Monte Cristo, in
 which year was it published, what is the
protagonist's name, and
how many chapters are there?" can be collapsed into
one large query
such as "basic information of the work".
   - If (and only if) hiding has passed the
uniqueness self-check:
the query must not leak the proper name, and several
constraints
pointing to the same entity still count as 1 large
question. If the
uniqueness self-check is not passed, name the object
and then
deepen, rather than outputting a riddle that will be
recognized as
the wrong query.
5. When to stop rather than return a harder query:
not every query
can keep becoming harder. Learn to stop at a
suitable time, rather
than forcing the task to finish:
  - If a next-round query that is **harder than the
current one**
and **not a platter** cannot be written, then stop.
  - If all information in the trajectory has already
been asked by
the query, or is already included by the rubric,
then stop.
  - If all information that is not included cannot
be fused with the
 existing query into one main line by deepening in
depth / deepening
 in width / hide entity, that is, adding it would
become 3 or more
large questions, or a platter, then stop. Always
check how many
sub-questions there are by meaning, not by question
marks.
  - If the new query largely changes the previous
content and does
not contain the previous asking, then stop.
  - If the information in the trajectory is very far
from the
current theme, such as a wrong answering purpose and
research
object, then stop.
  - If writing the query would need fabricated
content, do not force
 a new query, then stop.
  - If the current conditions are not enough to
locate the entity
**uniquely** (a more famous distractor of the same
name/same
year/same class exists, or only one superlative is
used), do not
hide the entity. Switch to deepening in depth/width
after naming. If
 that would lose the theme or become a platter, then
stop.
  - If the new query would make the answerer
reasonably ask "which
island / which song / which hurricane / which
series", or retrieval
would first hit another well-known object, then stop
(or switch back
 to naming). Do not force a riddle.
  - If the retrieved trajectory contains content
that is ambiguous
with the main line of the current checkpoint, then
stop.
6. In query wording, do not fabricate terms for
professional depth.
Plain language is enough. The query must be
**self-contained**: the
model can see only the current query:
  - Do not write "based on the above / previous text
/ previous
round / according to the trajectory". The answering
model can see
only one standalone query.
  - Do not write "deepen", "widen", "hide entity",
"do not name
explicitly", or other harder modes. The query stands
alone and must
not contain meta-operations.
7. Positive example (deepen with the name kept. This
is the default
way to write): when the current query already names
Vostok, the next
 query still writes Vostok and only asks the
mechanism: "How did
gas-trapping and isotopic measurements from the
Vostok ice core help
 constrain the timing of past atmospheric CO2
changes relative to
temperature shifts?"
  Dependency chain: measurement meaning (bubble CO2
vs ice-isotope
temperature proxy, aligned on the same core) -> age
scale -> which
comes first -> how this constrains drive-feedback.
This is already
harder than "What is the Vostok ice core called",
and the name need
not be hidden.
  Negative: "Antarctic deep-ice drilling..." written
as a long
string but with Vostok deleted: EPICA / Greenland
ice cores also
look similar, and locating is not unique.
  Negative: only listing locating constraints,
without asking how
they help constrain a mechanism: only a riddle,
and the depth is
not enough.
  Negative: "What is this ice core called, how deep
was it drilled,
does CO2 lag temperature, and what is its climate
meaning?": a
platter, not one mechanism main line.

## Rule 2: rubric-rewriting rules
The rubric serves the new query and must change with
the query. The
old checkpoints cannot simply be reused. First list
the facets that
the new query must answer, then write a checkpoint
for each facet:
add what the query added, and change what the query
changed. Then
decide from the query which fine points must be
answered and which
can be relaxed.
Whether to keep a current checkpoint depends only on
whether
deleting it makes the answer to the query less
complete: if deleting
 it would hurt completeness, do not delete it. If
missing it could
still count as answering the query fully, it may be
dropped.
1. **The query becomes harder -> add the new
must-answer points
(main rule)**: what the new query asks beyond the
old query (a new
facet, a new hop, new entity identification, a new
cause/mechanism)
must be written as new checkpoints. If the old query
is still
contained in the new query, the old checkpoints must
also be kept.
For example:
  - After deepening in depth, even if it is not
asked explicitly, if
 a checkpoint is a premise of later search, keep
this checkpoint.
  - After widening, if missing an old checkpoint
would hurt the
completeness of answering the query, keep the old
checkpoint.
  - If the entity is truly hidden (and the
uniqueness self-check has
 passed): the attributes used for locating in the
query should no
longer be must-answer checkpoints. Write "correctly
identify the
target entity" as one checkpoint. If the query still
names the
object, do not treat "saying this proper name" as
new difficulty.
  - **Do not pile trajectory leftovers into an
encyclopedia list**:
add only the facets needed to answer the new parent
query. A song /
a match should not be expanded into dozens of
production-trivia
checkpoints. If missing one item does not hurt
"answering this large
 query fully", do not keep it. When the object is
identified
wrongly, the whole paper is already 0. Piling rubric
items only
makes scoring more brittle, and does not make the
query fairer.
2. **Set tightness from the query**: the scoring
object is the
answer to the query. If answering this checkpoint
makes the answer
better (more complete, more organized, and so on),
keep this
checkpoint. If answering this checkpoint does not
change answer
quality much, rewrite or delete this checkpoint
according to the
query.
3. Checkpoints stay objective and concrete, and one
checkpoint is
one checkable fact:
  - The number of checkpoints need not match the
number of questions
 one to one. Checkpoints match the number of facts
one to one.
  - If a must-answer facet has several facts in the
trajectories
that can be judged true or false independently,
**they must be split
 into several items**. Do not bundle them into one
item with and /
including / noting A, B, and C. If any sub-fact in
one item is not
written, the whole item is judged as not passed, and
scoring is
distorted. A, B, and C need to be split into 3
single checkpoints,
that is, including A, including B, including C. Do
not fabricate
content that the trajectories do not have, and avoid
repetition and
omission.
4. If there are several trajectories, combine their
information and
write the most accurate checkpoints with
discrimination.
[Example] The query asks "How was the heroine's
acting in Roman
Holiday?", and the checkpoints include:
  - Keep: first identify that the heroine is Audrey
Hepburn
(although the query does not directly ask who the
heroine is, this
step is the key to the next step. Missing the object
does not count
as answering fully).
  - Keep: she won the Oscar for Best Actress for
this film (use a
commonly accepted evaluation to support "how the
acting was").
  - Keep: name highlight scenes such as riding a
scooter around Rome
 and the emotional change after the haircut, and
state which
emotional layers she played.
  - Keep: use concrete descriptions of her
performance in
contemporary/later reviews (natural, restrained, and
so on), rather
than an empty compliment.
  - Do not keep: exact box office, running time,
premiere date.
answering them does not better explain whether the
acting was good.
  - May rewrite: change "she brought the role to
life / the acting
was excellent" into "state that in this film,
through contrasting
performance, she showed the princess's royal
restraint and the
relaxation/attraction when she wanted to be an
ordinary person":
empty praise is not objective enough. It must land
on concrete
checkable evidence.
  - Do not keep: street names of filming locations,
costume
designer, Hepburn's biography: unrelated to "how
this acting was".
  - May rewrite: change "famous critic Can commented
that Hepburn
used subtle expressions to hold up the contrast of
the princess
wanting to be an ordinary person" into "mention any
one comment from
 a famous critic": to prevent an overly strict
requirement.
  - Grain negative example: do not write "identify
the actor as
Hepburn, and mention that she won the Oscar". These
are two facts
that can be judged true or false independently and
should be split.

## Return format
Output JSON only. If a harder query can be written
under the
query-writing rules, use the continue format.
Otherwise use the stop
 format.
Both thinking and returned content are in English.

When continuing:
{
  "query": "next-round question in English",
  "rationale": "in English: the at most two
super-questions that
cover all subproblems without loss (if this needs
three or more, you
 must have returned end instead). Why the new query
is strictly
harder. Confirm it is not a narrower slice and not a
platter. Which
proper names from the current query were kept (if
any were dropped,
why uniqueness still holds). If the entity is
hidden: intended
entity, nearest confounders, and how the constraint
set rules each
confounder out. Which new checkpoints were added.
Which old
checkpoints were kept or dropped and why dropping
does not make a
complete answer worse",
  "rubric": {
    "checkpoints": [
      {"content": "checkable point in English"}
    ]
  }
}

When stopping:
{
  "query": "end",
  "rationale": "in English: why a harder query is
impossible without
 leaving the theme, inventing facts, making a
fill-in platter, or
narrowing into a smaller slice of the current
question",
  "rubric": {"checkpoints": []}
}
\end{verbatim}}

For directed extension, insert the current weaknesses and query-writing directions before ``\#\# Procedure'' in the prompt shown above:

{\scriptsize\begin{verbatim}
## Current model weaknesses and query-writing
directions
1. [weakness]
Query-writing or evaluation direction:
[query-writing or evaluation
direction]
The list above is ordered from more frequent to less
frequent. The
earlier items are more common. When writing the next
query, first
obey all query-writing rules below. If related facts
in the
trajectories can support them, prefer writing these
weaknesses as
the next hop or the next facet that the new query
should test, and
follow the query-writing or evaluation direction of
that item.
Weaknesses only give a preferred query-writing
direction, and are
not mandatory: if they do not match facts in the
trajectories, or if
 adding them would violate the query-writing rules,
do not force
them in. Do not violate the query-writing principles
in order to
target a weakness, and do not fabricate facts that
are not in the
trajectories.
\end{verbatim}}

\subsection{Policy-Model System Prompt at Evaluation}

Some benchmark evaluations use the system prompt below. Compared with the training prompt, it requires both the thinking process and the final answer to be in English.

{\scriptsize\begin{verbatim}
# Role
You are a deep research assistant. You reach the
final answer
through multi-turn retrieval and thinking.

# Tools
You can use `tavily_search` for web retrieval. Split
the query into
keywords (entities, time, terms, synonyms) and
retrieve in parallel.

# Procedure
1. Stay professional, rigorous, and factual. Write
the conclusion
from the retrieval results. If you do not know or
cannot answer, say
 that you do not know.
2. If retrieval fails or the results conflict,
search again with
different keywords or scope.
3. Do not call the same tool again with the same
arguments.

# Output
- Both the thinking process and the final answer use
English.
- Mark the evidence source of key conclusions.
\end{verbatim}}

\FloatBarrier
\section{Training Procedure}
\label{app:train}

The training procedure is as follows. At the start of each epoch, capability-boundary probing is run first, giving the direction set $\mathcal{D}$. Then, in 112 steps, each step draws a batch of tasks and routes them by the group-mean pass rate: overly hard tasks return to the dataset, tasks of moderate difficulty enter the training set and receive a GRPO update with process rewards, and mastered tasks enter the extension set, rewrite the query and the rubric along $\mathcal{D}$, and are written back to the dataset.

\FloatBarrier
\section{Task-Synthesis Quality Checking Criteria}
\label{app:audit}

\begin{table}[H]
  \caption{Checking criteria for synthesized-task quality.}
  \label{tab:audit}
  \begin{center}
    \scriptsize
    \renewcommand{\arraystretch}{0.92}
    \setlength{\tabcolsep}{3pt}
    \begin{tabular}{c p{0.86\columnwidth}}
      \toprule
      \textbf{Score} & \textbf{Criterion} \\
      \midrule
      \rowcolor{gray!18}
      \multicolumn{2}{l}{\textbf{The task is meaningful}} \\
      0 & Not meaningful: facts are simply piled up, or unrelated themes are forced together, and the query itself does not hold. \\
      1 & Meaningful: the query lands on a real object or event that can be pursued, and every facet serves this one query. \\
      \rowcolor{gray!18}
      \multicolumn{2}{l}{\textbf{The task tests deep research}} \\
      0 & Does not test it: one retrieval, an excerpt, or memory is enough, or the query only asks for a list, without decomposing the problem, verifying across sources, and synthesizing. \\
      1 & Tests it: the model must decompose the problem, retrieve and verify multi-source evidence over multiple steps, and write a long answer that can be checked. \\
      \rowcolor{gray!18}
      \multicolumn{2}{l}{\textbf{Harder than the original task}} \\
      0 & Not harder: only the wording is rewritten, the sentence is lengthened, or an original requirement is deleted. \\
      1 & Harder: one more hop, one more facet, or the hidden entity must first be located, and the original requirements remain. \\
      \rowcolor{gray!18}
      \multicolumn{2}{l}{\textbf{Solvable with a fairly clear answer}} \\
      0 & Unsolvable, or without a fairly clear answer. Retrieval cannot find enough evidence, the constraints point to several objects, or the answer is only vague discussion that cannot be judged. \\
      1 & Solvable, with a fairly clear answer. Retrieval from the query can find the evidence needed to answer, and the facts that a qualified answer must cover are determined. \\
      \rowcolor{gray!18}
      \multicolumn{2}{l}{\textbf{The rubric is checkable}} \\
      0 & Not checkable: rubric items are vague, for example only asking for completeness or insight, or one rubric item bundles several facts and cannot be judged on its own. \\
      1 & Checkable: each rubric item is one smallest fact that can be judged alone, and matched to a source, number, proper name, or literature location. \\
      \rowcolor{gray!18}
      \multicolumn{2}{l}{\textbf{The rubric does not go beyond the query}} \\
      0 & Goes beyond: some rubric item does not help answer this query, for example it asks about another object or another event, requires an old query that the current query has already removed, or writes in a later event unrelated to answering. \\
      1 & Does not go beyond: every rubric item falls inside the object and facets asked by the query. Related facts that the query does not name one by one, but that make the answer more complete and more accurate if written in, also count as not going beyond. \\
      \rowcolor{gray!18}
      \multicolumn{2}{l}{\textbf{The rubric does not omit key points}} \\
      0 & Omits: a key point required by the query is missing from the rubric, or the rubric covers only the edges and misses a required point. \\
      1 & Does not omit: the rubric covers the key points required by the query, and the key facts needed for a correct answer are all in the rubric. \\
      \bottomrule
    \end{tabular}
  \end{center}
\end{table}

\end{document}